\documentclass[conference]{IEEEtran}
\IEEEoverridecommandlockouts

\usepackage{cite}
\usepackage{amsmath,amssymb,amsfonts}
\usepackage{algorithmic}
\usepackage{graphicx}
\usepackage{textcomp}
\usepackage{xcolor}
\usepackage{cite}
\usepackage{pdfpages}
\usepackage{caption}
\usepackage{booktabs}
\usepackage{subcaption}
\usepackage{array}
\usepackage[en-US]{datetime2}
\usepackage[linesnumbered]{algorithm2e}
\usepackage{fancyhdr}
\usepackage{lipsum}
\newcolumntype{P}[1]{>{\centering\arraybackslash}p{#1}}
\newcolumntype{M}[1]{>{\centering\arraybackslash}m{#1}}
\usepackage{multirow}
\usepackage{booktabs}
\usepackage{adjustbox}
\def\BibTeX{{\rm B\kern-.05em{\sc i\kern-.025em b}\kern-.08em
    T\kern-.1667em\lower.7ex\hbox{E}\kern-.125emX}}
\begin{document}

\title{Autonomous Navigation for Human-Following Robots Based on Optimized Position Tracking
\thanks{* This work was supported in part by the National Science and Technology Council (NSTC), Taiwan, under Grant NSTC 112-2636-E-006-001 and NSTC 112-2628-E-006-014-MY3.}
}

\author{\IEEEauthorblockN{Cong-Thanh Vu}
\IEEEauthorblockA{\textit{Department of Mechanical Engineering} \\
\textit{National Cheng Kung University}\\
Tainan 70101, Taiwan\\
vuthanh.cdt@gmail.com}
\and
\IEEEauthorblockN{Hsin-Hui Huang}
\IEEEauthorblockA{\textit{Department of Mechanical Engineering} \\
\textit{National Cheng Kung University}\\
Tainan 70101, Taiwan\\
lucy890816@gmail.com}
\and
\IEEEauthorblockN{Yen-Chen Liu*}
\IEEEauthorblockA{\textit{Department of Mechanical Engineering} \\
\textit{National Cheng Kung University}\\
Tainan 70101, Taiwan\\
yliu@mail.ncku.edu.tw}
}

\maketitle
\begin{abstract}
In the field of human-robot interaction, achieving flexibility in following and companionship with humans in real-world environments presents numerous challenges. Traditional methods typically restrict robots to fixed positions relative to humans, such as tracking from behind, in front, or side-by-side, limiting their adaptability in various workspaces. This study introduces a novel navigation framework designed to enhance the flexibility of mobile robots in adjusting their tracking positions to accommodate workspace constraints. Initially, a virtual workspace is established, including the tracking point, combined with the human-robot interaction space to define a non-collision tracking space. An optimization function determines the optimal tracking position based on the relative distances among the tracking point, obstacles, the robot, and the human. Once the tracking point is identified, MPPI is used to help the robot follow the human through the optimal tracking point and avoid obstacles during movement. The method is implemented on ROS2 and validated in simulation environments using Gazebo and real-world experiments. Results demonstrate the efficacy of the method in enabling robots to follow and accompany humans with increased adaptability in limited and varying workspace environments. This flexible tracking capability allows the robot to adjust its path dynamically, maintaining optimal proximity to the human and enhancing interaction quality and operational efficiency in diverse scenarios.
\end{abstract}


\section{Introduction}
In light of the rapid advancements in robotics technology, there has been a significant focus on improving human-robot interaction (HRI) and enabling robots to seamlessly integrate into real-world environments alongside people \cite{haramaki2020broadcast,goto2020method}. A common objective in both research and industry is to bring robots closer to people and enable them to coexist and collaborate in real-world scenarios.  The ability of robots to follow humans is a critical aspect of HRI \cite{chen2022human}. Besides, mobile robots that can follow humans have found numerous applications in various fields, including manufacturing, logistics, healthcare, and public spaces \cite{jung2012control}. In manufacturing, robots can follow workers within a factory, assisting them with various tasks. In healthcare, robots can accompany medical staff, aiding them in patient care activities. Moreover, human following also offers convenience to individuals in public spaces such as shopping malls and airports, where assistance may be required in handling large luggage \cite{shin2020optimization}.

Traditionally, tracking humans from behind is common, often using laser-based recognition to locate the target's feet combined with PID controllers \cite{leigh2015person}, or deep learning with RGB-D cameras for motion prediction \cite{lee2018robust}. However, these methods struggle with occlusion and lack robust obstacle avoidance. To address this, Chien et al. \cite{van2022collision} applied Ultra-Wideband (UWB) sensors with a perception framework and the Dynamic Window Approach (DWA) for congestion handling and obstacle avoidance. Nevertheless, following from behind can cause discomfort, as humans may feel the need to check the robot frequently, raising safety concerns.

Recent approaches aim to improve comfort and interaction by tracking alongside or ahead of humans. Yao et al. \cite{yao2021laser} proposed a system for side-by-side tracking but relied on corridor detection. Xue et al. \cite{xue2022uwb} addressed abrupt human direction changes but lacked dynamic obstacle avoidance. Side-by-side cane-type robots have been developed for close-range guidance \cite{liu2023close,yan2021human}, though suited for specific tasks. Social models have also been used to predict human behavior and improve interaction \cite{repiso2020adaptive}. Moving ahead requires anticipating human actions \cite{nikdel2021lbgp,nikdel2018hands}, but behavioral uncertainty \cite{kastner2022human} complicates accurate prediction, and misjudgments may obstruct movement or cause collisions.

However, in the real world, the environment has limitations in terms of dimensions, which can make it impractical for the robot to always move side-by-side with the human. In such cases, the robot should move behind the human to navigate through limited spaces. Additionally, there are scenarios where the robot may not always need to follow directly behind or alongside the human. The robot can adapt its position or even move forward when necessary, especially when encountering dynamic obstacles obstructing its path behind or on the sides. To address this, we propose a novel approach that enhances a robot's adaptability in human-following tasks. A virtual tracking region around the human is defined, and an objective function identifies the optimal tracking point based on workspace characteristics and human-robot positioning. A customized Model Predictive Path Integral (MPPI) planner is then applied for efficient human tracking. 

The key contributions of this research are as follows. The proposed framework enables the robot to adaptively follow humans by dynamically switching between front, behind, or side positions without spatial constraints. A novel algorithm is introduced to identify optimal tracking points, effectively balancing collision avoidance and workspace limitations. Additionally, an MPPI-based controller is developed for efficient local planning, ensuring safe navigation while maintaining a suitable distance within the virtual following zone.
\begin{figure}[t]
\centerline{\includegraphics[scale=0.535,page=1]{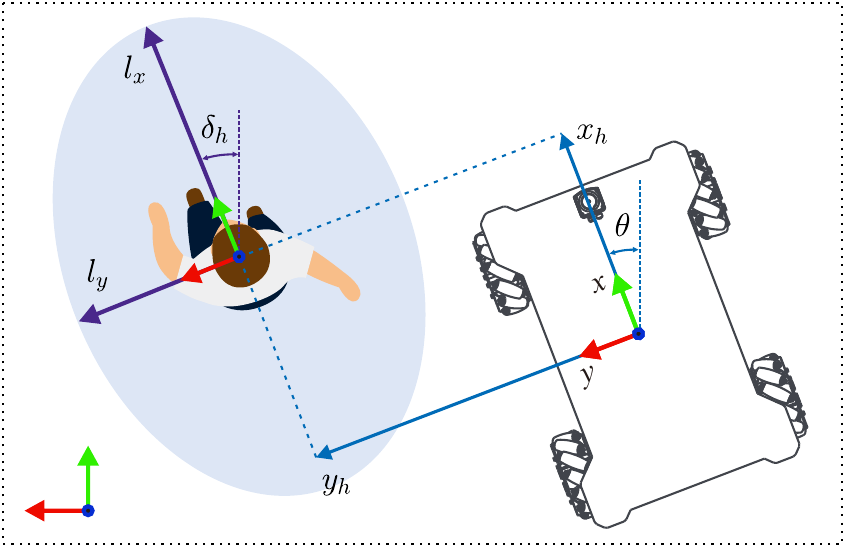}}
\caption{Illustration of the relative positions between the human and the robot, alongside the virtual following zone.}
\label{fig:human_following_space}
\end{figure}
\section{Methodology}\label{sec:Methodology}
\subsection{Optimizing Human-Goal Following}
In the task of following the human, besides tracking the target, the robot needs to maintain a safe distance. Thus, we assume the virtual following space is designed as an ellipse encompassing a set of $n$ tracking points $G_i=[x_i,y_i]^T\in\mathbb{R}^2$ with $i=1,...,n$ lying on the ellipse with the position of the human $H=[x_h, y_h]^T\in\mathbb{R}^2$ as illustrated in Fig. \ref{fig:human_following_space} that can be determined by sensors such as Lidar or Ultra Wide Band (UWB). The robot will maintain a safe distance within the ellipse and must not exceed these positions to ensure the safety of the human. The set of goal points can be obtained as follows:
\begin{align}G_i=\begin{bmatrix}
x_h\\
y_h
\end{bmatrix}+\begin{bmatrix}
\cos(\delta_h )  & -\sin(\delta_h ) \\ 
 \sin(\delta_h ) & \cos(\delta_h  )
\end{bmatrix}\begin{bmatrix}
l_x\cos (\phi_i)\\ 
l_y\sin(\phi_i)
\end{bmatrix},
\end{align}
where  $\phi = \left\{ \phi_i \right\}_{i=1}^n$, with $\phi_i\in[0,2\pi)$ represents the corresponding angles within the virtual following area. The parameters $l_x$ and $l_y$ denote the lengths of the two axes of the ellipse defining the virtual following space, while $\delta_h $ represents the orientation of the human.

After determining the tracking points for the robot within the designated virtual following area, this set of points is evaluated to minimize the likelihood of collision with obstacles, particularly the boundaries of the working environment. The collision space $C_i=[x_i,y_i]\in\mathbb{R}^2$ with $i\in[1,m]$, where $m$ is the total number of collision points $(m<n)$. The collision space is determined by the following expression:
\begin{align}
C = \left\{ G \, \middle| \, \| G - L \|_2 < d \right\},
\end{align}
here $L_i=[x^l_i,y^l_i]\in\mathbb{R}^2$ with $i=1,...,k$ represents the position of obstacles in the workspace detected by Lidar sensors relative to the coordinate system mounted on the robot, where $k$ is the total number of obstacle points, and $d$ denotes the collision distance.

By taking the difference between the human-following zone $G$ and the collision area $C$, we can determine the zone $P$, representing the space where the robot can follow the human without collisions:
\begin{align}
    P=G\setminus C.
\end{align}

Once the set of collision-free following points has been established, our next task is to identify an optimal point to facilitate the robot's natural navigation while accompanying the human. This can be achieved by formulating an objective function that evaluates the desirability of each point based on criteria such as the distance between the human and the tracking point, the distance between the tracking point and the robot, and the distance between the tracking point and obstacles. This objective function can be expressed as follows:
\begin{align}
O=\alpha \text{ dist}\left (P,\text{human}\right )+\beta \text{ dist}(P,\text{robot})+\gamma\text{ dist}(P,\text{obs}).
\end{align}

During navigation, the robot selects the closest point to the human within the tracking space $P$ to improve interaction and reduce the human's need to check the robot, minimizing discomfort. To evaluate this, we use the cost function $\text{dist}(P, \text{human}) = \| P - H \|$. However, proximity to the human alone may cause navigation issues if the selected point is far from the robot. To address this, we introduce $\text{dist}(P, \text{robot})$ to balance point selection between proximity to the human and the robot. For collision avoidance, $\text{dist}(P, \text{obs})$ evaluates the suitability of points near obstacles. Weighting coefficients $\alpha$, $\beta$, and $\gamma$ assign importance to each criterion based on navigation priorities. By minimizing the objective function, the robot determines the optimal tracking point $F = [x_f, y_f]^T \in \mathbb{R}^2$ that meets these criteria. The weighting coefficients of the objective function in this paper are set to $\alpha = 10.0$, $\beta = 5.0$, $\gamma = 6.0$.
\subsection{Local Planner-Based Human Following Task}
After determining the coordinates of the tracking point within the virtual tracking area around the human at each moment, a local planner based on the MPPI controller is devised to be applied on the omnidirectional platform equipped with mecanum wheels. The flexible mobility of holonomic motion, along with the controller designed for human-following tasks, enables the robot to move smoothly, closely following humans without collisions.
\subsubsection{MPPI Algorithm}
MPPI \cite{williams2018information} is introduced to address Stochastic Optimal Control problems for discrete-time dynamical systems described by:
\begin{align}
\mathbf{x}_{t+1} = \mathcal{F}(\mathbf{x}_{t}, \tilde{\mathbf{u}}_{t}),\ \tilde{\mathbf{u}}_{t} \sim \mathcal{N}(\mathbf{u}_{t}, \Sigma),
\end{align}
where $\mathbf{x}$ represents the state of the model at time step $t$. $\mathcal{F}$ denotes a nonlinear state transition function, and $\tilde{\mathbf{u}}_{t}$ signifies a noisy input drawn from a Gaussian distribution with mean $\mathbf{u}_{t}$ and variance $\Sigma$, with $\mathbf{u}$ represents the input command. Additionally, the state equation is established based on kinematic state variables similar to previous studies \cite{ngo2022fault,huzaefa2021force}, with define $\mathbf{x}=[x,y,\theta,\dot{x},\dot{y},\dot{\theta}]^T$. The procedure of MPPI involves generating $K$ input sequences $\tilde{U}_k$, indexed by $k \in [1,K]$ from a distribution $\mathcal{N}(\mathbf{u}_t, \Sigma)$. These input sequences are then simulated to produce $K$ state trajectories $X_k$ spanning a horizon $T$:
\begin{align}
X_{k}=[\mathbf{x}_{0}, \mathcal{F}(\mathbf{x}_{0},\tilde{\mathbf{u}}_{k,0}), \ldots, \mathcal{F}(\mathbf{x}_{k,T-1},\tilde{\mathbf{u}}_{k,T-1})].
\end{align}

The evaluation of each sample involves computing the total cost $S_k$, including stage and terminal costs. Subsequently, the importance sampling weight $w_k$ is determined by comparing the cost of sample $k$ to the minimum sampling cost $S_{\text{min}}$:
\begin{align}
w_{k}=\frac{1}{\eta}\exp\left(\frac{-1}{\lambda}(S_{k}-S_{\text{min}})\right),\ \sum_{k=0}^{K-1}w_{k}=1,
\end{align}
with normalization coefficients $\eta$ and $\lambda$ serving as tuning parameters, the approximate control input $U$, which is closely the optimal control input sequence can be obtained as follows:
\begin{align}
U=\sum_{k=0}^{K-1}w_{k}\tilde{U}_{k}.
\end{align}

Subsequently, the initial input $u_0$ from the calculated sequence $U$ is employed to control the robot.
\subsubsection{Cost Formulation}
In order to assess the cost $S_{k,t}$ for the human-following task, we consider each sample $k$ and at each time step $t$ within the horizon $T$. This cost is determined by the following components:
\begin{align}
S_{k,t}=C_{\text{collision}}+C_{\text{safety}}+C_{\text{tracking}}.
\end{align}

The collision avoidance ($C_{\text{collision}}$) component is designed to aid the robot in navigating around obstacles during its movement, thereby ensuring its safety. It functions by maintaining a safe distance $R$ from obstacles. If the robot comes too close, within the predefined safe distance, it will incur a penalty of $r_{\text{collision}}$. The structure of this penalty function is as follows:
\begin{align}
C_{\text{collision}} =
\begin{cases}
r_{\text{collision}} & \text{if }d_c < R \\
0 & \text{otherwise}
\end{cases},
\end{align}
with $d_c$ representing the nearest distance to the obstacle detected by the lidar sensor.

Additionally, to ensure safety for the human by maintaining a safe distance $M$ from the robot to the human, a penalty score $r_{\text{safety}}$ is introduced for the cost function $C_{\text{safety}}$ as follows:
\begin{align}
C_{\text{safety}} =
\begin{cases}
r_{\text{safety}} & \text{if } d_s < M \\
0 & \text{otherwise}
\end{cases},
\end{align}
where $d_s$ denotes the distance between the robot and the human.

The tracking cost function $C_{\text{tracking}}$ helps the robot follow the reference point determined based on the proposed algorithm and is expressed as follows:
\begin{align}
C_{\text{tracking}}=k_x(x_f-x_t)^2+k_y(y_f-y_t)^2+k_a(\delta_h-\theta_t)^2,
\end{align}
where  $k_x$, $k_y$ and  $k_a$ are scaling factors aiding the robot in achieving the tracking positions $x_f$, $y_f$, and the angle $\delta_h$, respectively.

We set $r_{\text{safety}}=30.0$, $r_{\text{collision}}=10000$, $k_x=60.0$, $k_y=60.0$, $k_a=20.0$.
\begin{figure}[htbp]
\centering
\begin{subfigure}{0.23\textwidth}
\includegraphics[scale=0.33,page=1]{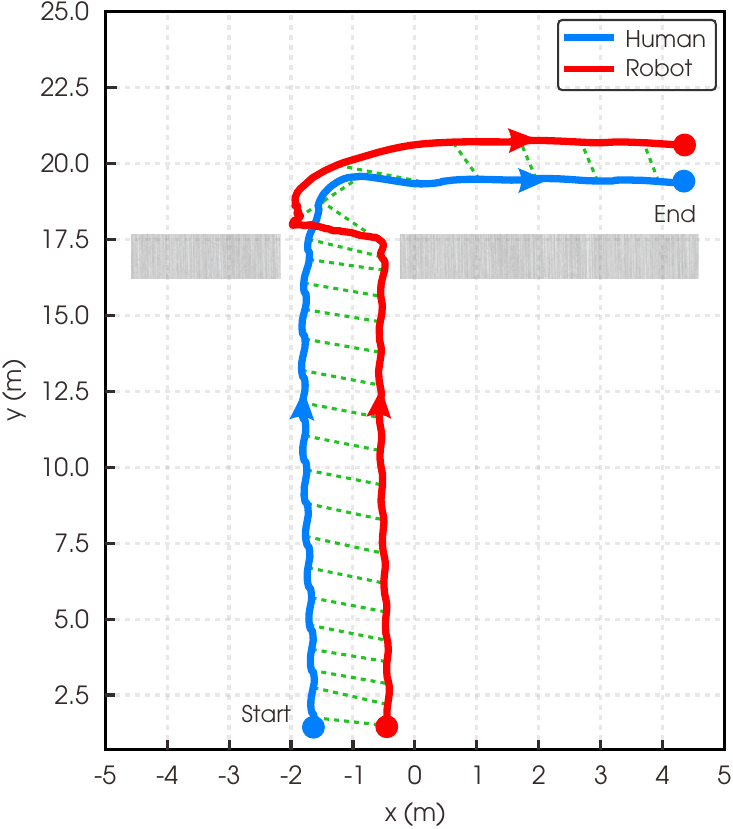}
\caption{}
\label{fig:s1_traj}
\end{subfigure}
\hfil
\begin{subfigure}{0.22\textwidth}
\includegraphics[scale=0.33,page=1]{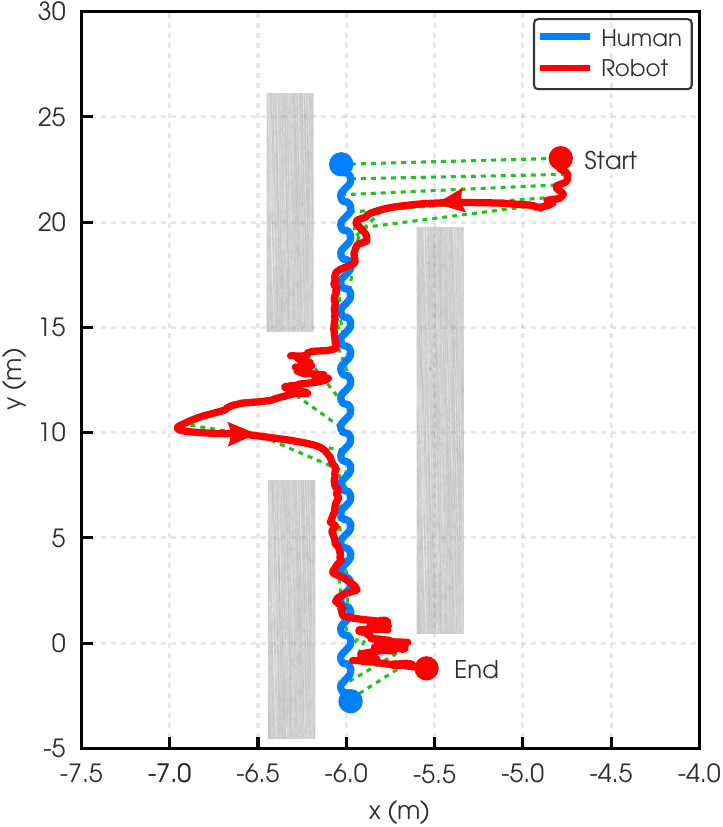}
\caption{}
\label{fig:s3_traj}
\end{subfigure}
\caption{Trajectories of the human and robot: green dashed lines indicate positions at specific times, and solid gray lines represent obstacles. (a) Scenario 1. (b) Scenario 2.}
\label{fig:s1s3_traj}
\end{figure}
\section{Results and Discussion}\label{sec:Results}
\subsection{Simulation Results}
\begin{figure*}[t]
\centering
\begin{subfigure}[T]{0.32\textwidth}
\includegraphics[scale=0.33,page=1]{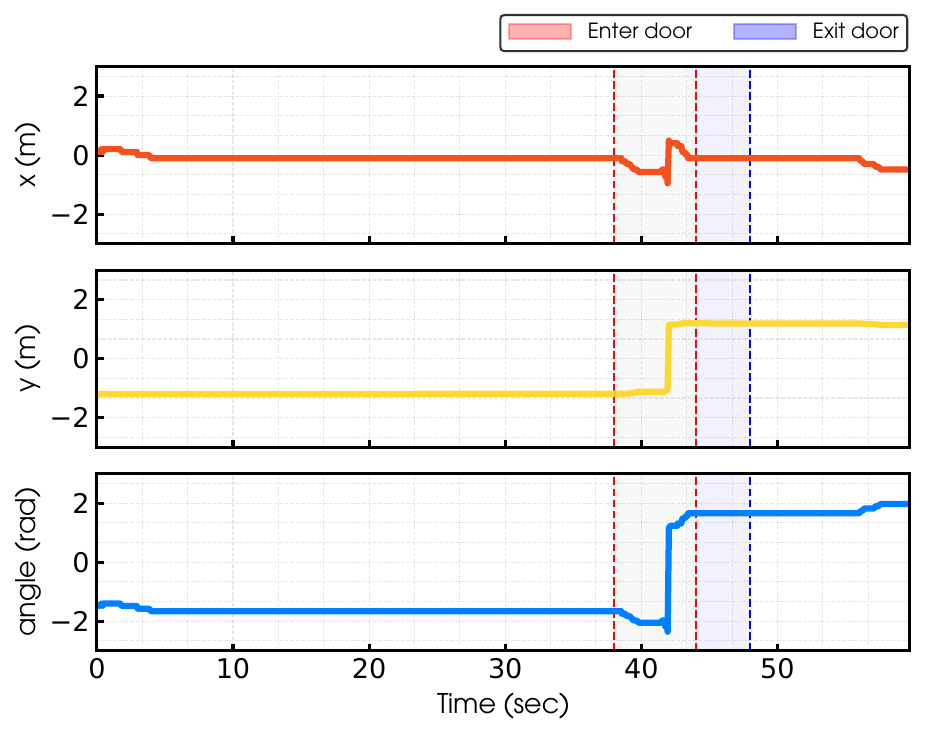}
\caption{}
\label{fig:s1_optimal}
\end{subfigure}
\begin{subfigure}[T]{0.32\textwidth}
\includegraphics[scale=0.33,page=1]{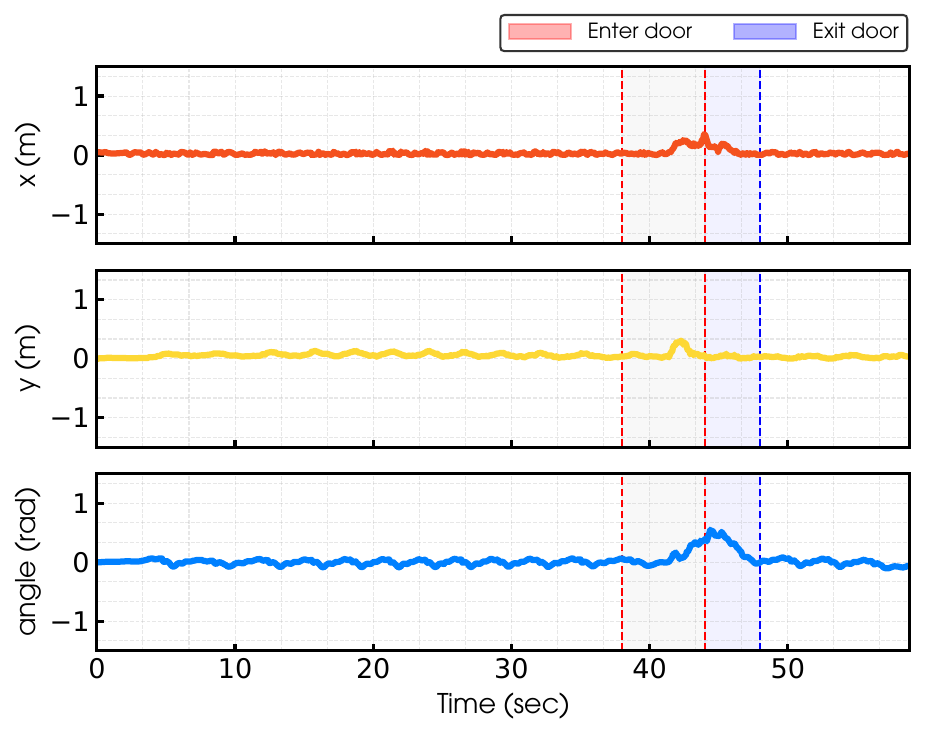}
\caption{}
\label{fig:s1_errors}
\end{subfigure}
\begin{subfigure}[T]{0.32\textwidth}
\includegraphics[scale=0.33,page=1]{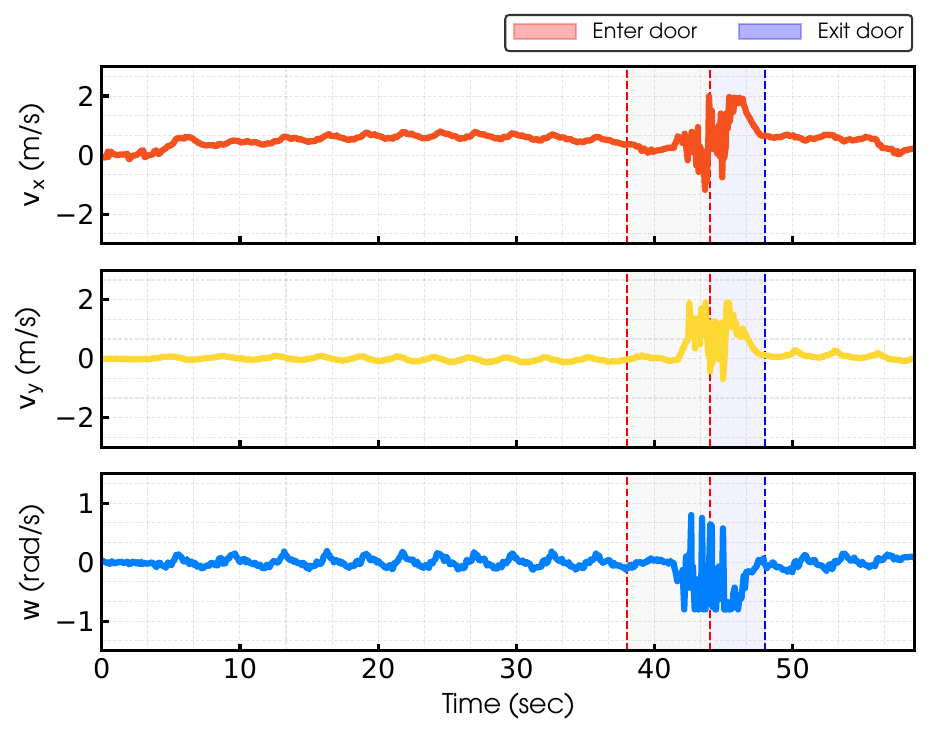}
\caption{}
\label{fig:s1_vel}
\end{subfigure}
\caption{Scenario 1 simulation results: (a) Optimal tracking positions in the human's coordinate frame, (b) Tracking errors along the $x$ and $y$ axes, and angular error between human and robot orientations, (c) Robot's linear and angular velocities.}
\label{fig:s1}
\end{figure*}
\begin{figure*}[t]
\centering
\begin{subfigure}[T]{0.32\textwidth}
\includegraphics[scale=0.33,page=1]{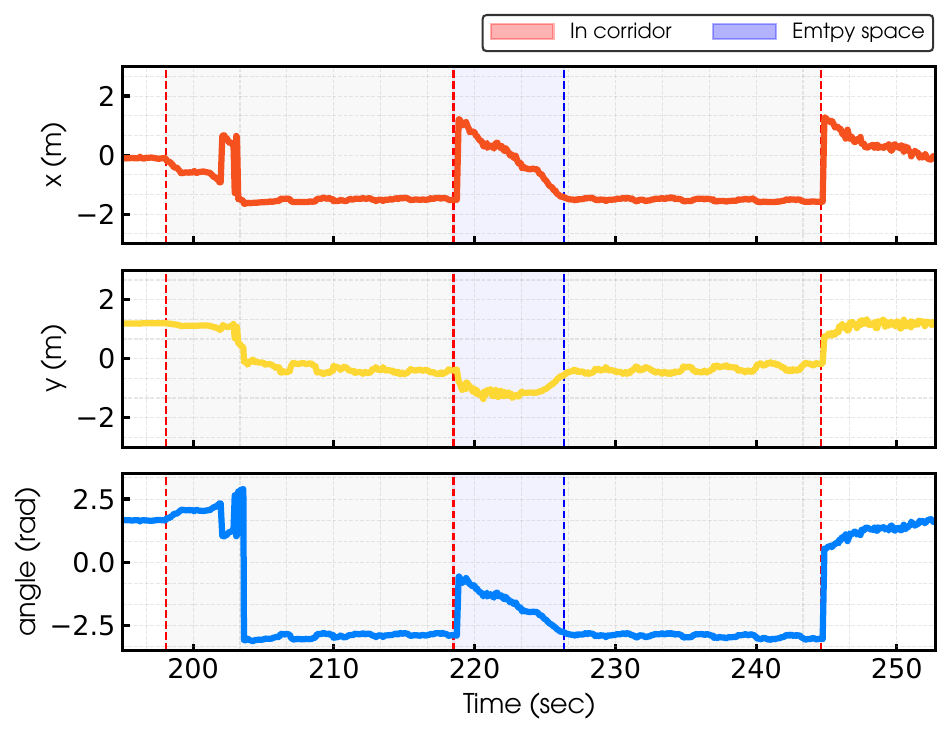}
\caption{}
\end{subfigure}
\begin{subfigure}[T]{0.32\textwidth}
\includegraphics[scale=0.33,page=1]{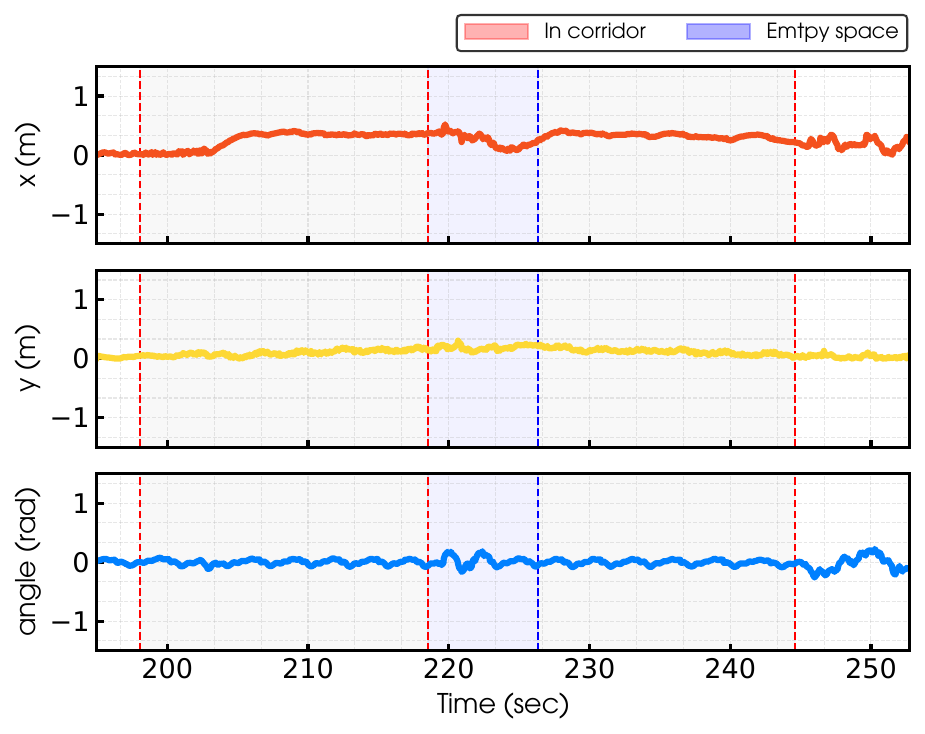}
\caption{}
\end{subfigure}
\begin{subfigure}[T]{0.32\textwidth}
\includegraphics[scale=0.33,page=1]{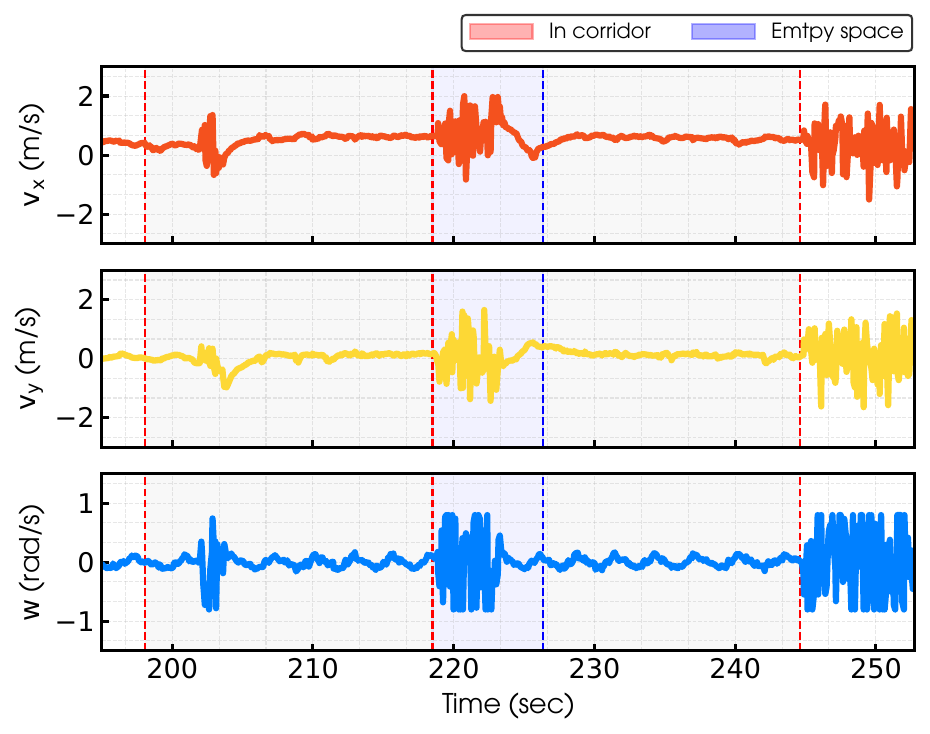}
\caption{}
\end{subfigure}
\caption{Scenario 2 simulation results: (a) Optimal tracking positions in the human's coordinate frame, (b) Tracking errors along the $x$ and $y$ axes, and angular error between human and robot orientations, (c) Robot's linear and angular velocities.}
\label{fig:s3}
\end{figure*}
\begin{figure*}[t]
\centering
\begin{subfigure}[T]{0.32\textwidth}
\includegraphics[scale=0.33,page=1]{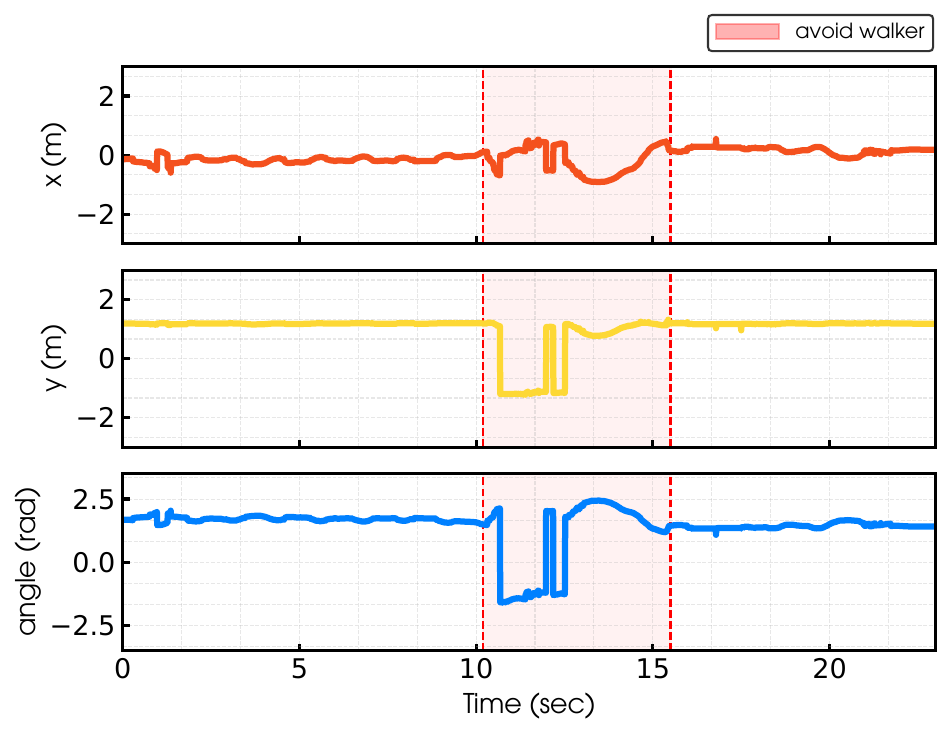}
\caption{}
\end{subfigure}
\begin{subfigure}[T]{0.32\textwidth}
\includegraphics[scale=0.33,page=1]{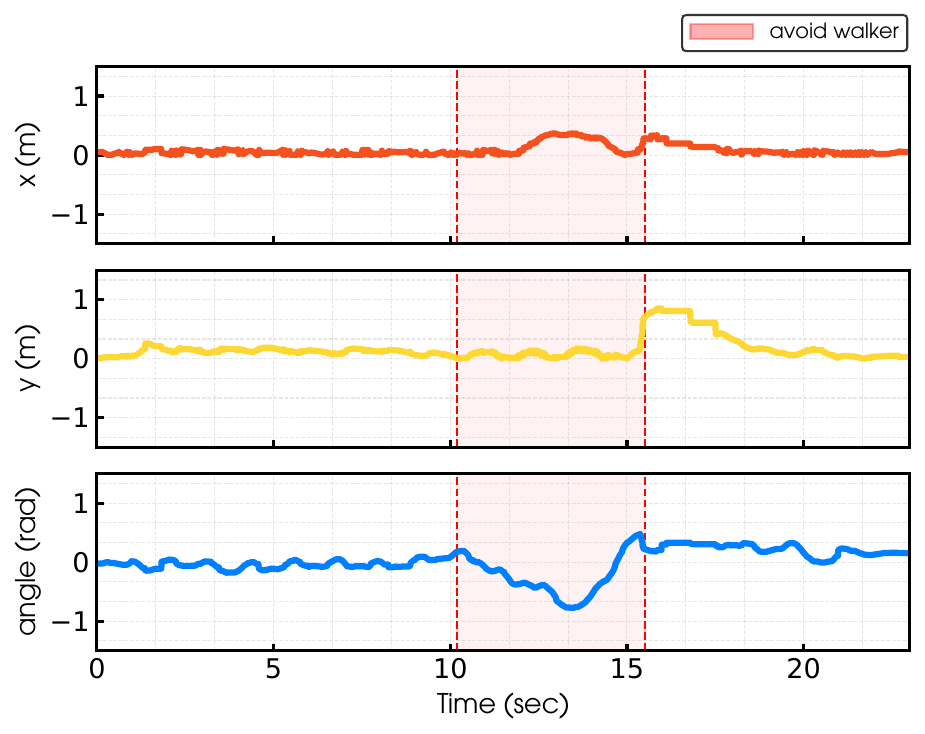}
\caption{}
\end{subfigure}
\begin{subfigure}[T]{0.32\textwidth}
\includegraphics[scale=0.33,page=1]{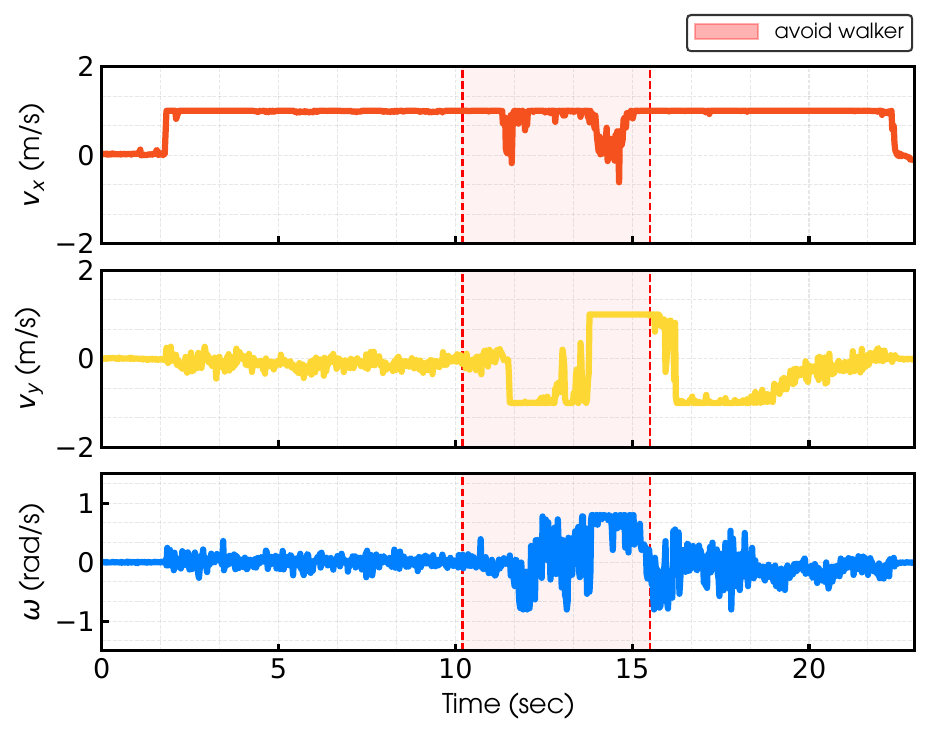}
\caption{}
\end{subfigure}
\caption{Experiment results: (a) Optimal tracking positions in the human's coordinate frame, (b) Tracking errors along the $x$, $y$ axes and angular error, (c) Robot's linear and angular velocities.}
\label{fig:exp1}
\end{figure*}
In order to verify the performance and stability of the proposed method, we conducted experiments on the approach in a realistic simulation environment using Gazebo. The testing environment is designed to simulate a warehouse comprising multiple workspaces with varying area sizes, alongside obstacles arranged throughout the movement space. The algorithms are implemented in ROS2 Humble and utilize CUDA Acceleration to enhance computational capabilities. The human movement speed is set to approximately 0.6 m/s to align with real-world human walking speeds. The dimension s of the virtual following zone are $l_x=1.6$ m and $l_y=1.2$ m. Two scenarios were verified: (1) a human moving between workspaces through a door, and (2) transitioning from a wide space to a narrow corridor with an empty zone to observe the robot's behavior. In the first scenario (Fig.~\ref{fig:s1_traj}), the robot initially tracked the human’s right side but switched to the left to avoid obstacles as the human passed through the door. The tracking waypoints adjusted dynamically, shifting the angle from $-1.57 \, \text{rad}$ to $-2.42 \, \text{rad}$ (Fig.~\ref{fig:s1_optimal}). Notably, when the human exited the door, the proposed method recognized the left workspace position as having enough clearance to adjust for the robot to get nearest to the human. Tracking errors (Fig.~\ref{fig:s1_errors}) oscillated around zero, with slight increases during transitions, and velocities (Fig.~\ref{fig:s1_vel}) remained close to $0.6 \, \text{m/s}$ with brief accelerations. In the second scenario (Fig.~\ref{fig:s3_traj}), the robot initially tracked on the human’s left side. As the human entered the corridor, the robot adjusted its position smoothly, avoiding sudden shifts. In the open section, it moved to the right for side-by-side tracking while maintaining a safe distance. Upon exiting, the robot transitioned back to a following position. Tracking errors along the $x$-axis remained around $0.25 \, \text{m}$, highlighting the robot’s ability to avoid obstacles and ensure smooth navigation.
\subsection{Experiment Results}
\begin{figure}[!h]
\centerline{\includegraphics[scale=0.56,page=1]{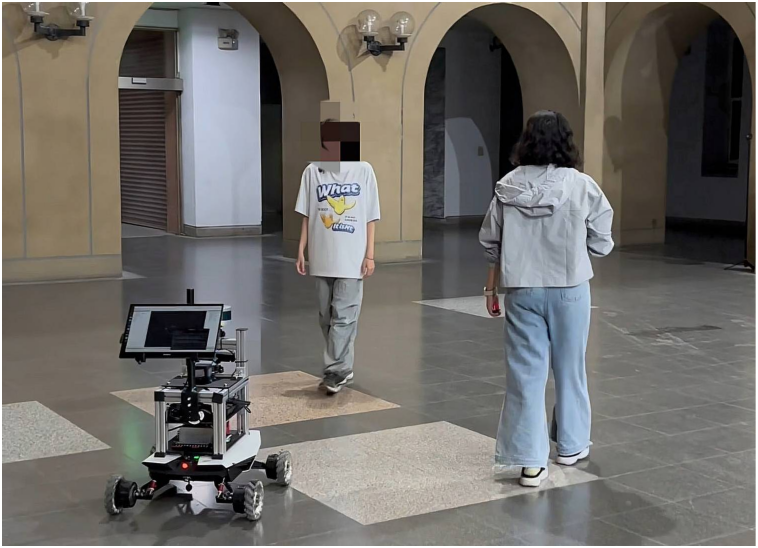}}
\caption{Experimenting with the human-following robot encountering approaching pedestrians.}
\label{fig:exp1_env}
\end{figure}

In this experiment, we evaluate the performance of the proposed method in a scenario where a robot accompanies a human in a space with sufficient room for the robot to follow the human side by side. Subsequently, we simulate a realistic case where a pedestrian approaches the robot's position and the human, as depicted in Fig.~\ref{fig:exp1_env}. The experimental results presented in Fig.~\ref{fig:exp1} show that when encountering a moving pedestrian as a dynamic obstacle, the optimal tracking point adjusts similarly to the simulated results. These adjustments significantly affect tracking errors and movement velocities as the pedestrian approaches. However, after successfully avoiding the moving object, tracking errors gradually diminish to $0$, while the tracking point repositions itself to maintain side-by-side tracking with the human. Although the robot successfully avoids obstacles during movement, its current behavior reveals a limitation in adaptability when encountering obstacles or pedestrians. Specifically, instead of proactively switching its tracking side from left to right (or vice versa) upon detecting an approaching pedestrian, the robot moves backward to avoid the obstacle and then returns to its original side.
\section{Conclusion}\label{sec:Conclusion}
In this study, we introduced a novel approach for the human-following robot, addressing the challenge of the robot encountering difficulties when operating in various environments with different layouts and spatial dimensions. This method allows the robot to efficiently monitor humans, autonomously identifying suitable tracking positions such as tracking from the front, behind, and side by side. An algorithm for finding tracking points based on workspace constraints and evaluations of the relative positions between the tracking point, robot, and human is suggested to determine the optimal tracking point. Subsequently, a local planner based on MPPI is designed for the task of human tracking, assisting the robot in tracking the searched target point and helping it avoid obstacles during control while maintaining a safe distance from the human. We verified the effectiveness of the method through real-world-like simulation environments in Gazebo and experiment in the real world, demonstrating the robot's efficient navigation ability. The robot can automatically switch tracking points based on different spaces and maintain an appropriate distance while following the human, while also being able to avoid obstacles during movement. Future work will involve validating the proposed method in real environments with various settings and considering predicting human behavior-based learning to enhance the robot's perception and interaction capabilities.
\bibliographystyle{IEEEtran}
\bibliography{reference.bib}

@article{chen2022human,
  title={Human mobile robot interaction in the retail environment},
  author={Chen, Yuhao and Luo, Yue and Yang, Chizhao and Yerebakan, Mustafa Ozkan and Hao, Shuai and Grimaldi, Nicolas and Li, Song and Hayes, Read and Hu, Boyi},
  journal={Scientific Data},
  volume={9},
  number={1},
  pages={673},
  year={2022},
  publisher={Nature Publishing Group UK London}
}

@article{van2022collision,
  title={Collision-Free Navigation in Human-Following Task Using a Cognitive Robotic System on Differential Drive Vehicles},
  author={Van Dang, Chien and Ahn, Heungju and Kim, Jong-Wook and Lee, Sang C},
  journal={IEEE Transactions on Cognitive and Developmental Systems},
  volume={15},
  number={1},
  pages={78--87},
  year={2022},
  publisher={IEEE}
}

@inproceedings{leigh2015person,
  title={Person tracking and following with 2d laser scanners},
  author={Leigh, Angus and Pineau, Joelle and Olmedo, Nicolas and Zhang, Hong},
  booktitle={2015 IEEE international conference on robotics and automation (ICRA)},
  pages={726--733},
  year={2015},
  organization={IEEE}
}

@inproceedings{lee2018robust,
  title={Robust human following by deep Bayesian trajectory prediction for home service robots},
  author={Lee, Beom-Jin and Choi, Jinyoung and Baek, Christina and Zhang, Byoung-Tak},
  booktitle={2018 IEEE international conference on robotics and automation (ICRA)},
  pages={7189--7195},
  year={2018},
  organization={IEEE}
}

@article{yan2021human,
  title={Human-following control of cane-type walking-aid robot within fixed relative posture},
  author={Yan, Qingyang and Huang, Jian and Yang, Zhaohui and Hasegawa, Yasuhisa and Fukuda, Toshio},
  journal={IEEE/ASME Transactions on Mechatronics},
  volume={27},
  number={1},
  pages={537--548},
  year={2021},
  publisher={IEEE}
}

@inproceedings{kastner2022human,
  title={Human-following and-guiding in crowded environments using semantic deep-reinforcement-learning for mobile service robots},
  author={K{\"a}stner, Linh and Fatloun, Bassel and Shen, Zhengcheng and Gawrisch, Daniel and Lambrecht, Jens},
  booktitle={2022 International Conference on Robotics and Automation (ICRA)},
  pages={833--839},
  year={2022},
  organization={IEEE}
}

@inproceedings{yao2021laser,
  title={Laser-based side-by-side following for human-following robots},
  author={Yao, Hanchen and Dai, Houde and Zhao, Enhao and Liu, Penghua and Zhao, Ran},
  booktitle={2021 IEEE/RSJ International Conference on Intelligent Robots and Systems (IROS)},
  pages={2651--2656},
  year={2021},
  organization={IEEE}
}

@inproceedings{xue2022uwb,
  title={UWB-Based Adaptable Side-by-Side Following for Human-Following Robots},
  author={Xue, Guang and Yao, Hanchen and Zhang, Yuanchao and Huang, Jiangyin and Zhu, Liqi and Dai, Houde},
  booktitle={2022 IEEE International Conference on Robotics and Biomimetics (ROBIO)},
  pages={333--338},
  year={2022},
  organization={IEEE}
}

@article{repiso2020adaptive,
  title={Adaptive side-by-side social robot navigation to approach and interact with people},
  author={Repiso, Ely and Garrell, Ana{\'\i}s and Sanfeliu, Alberto},
  journal={International Journal of Social Robotics},
  volume={12},
  pages={909--930},
  year={2020},
  publisher={Springer}
}

@inproceedings{shin2020optimization,
  title={Optimization-based path planning for person following using following field},
  author={Shin, Heechan and Yoon, Sung-Eui},
  booktitle={2020 IEEE/RSJ International Conference on Intelligent Robots and Systems (IROS)},
  pages={11352--11359},
  year={2020},
  organization={IEEE}
}

@inproceedings{jung2012control,
  title={Control algorithms for a mobile robot tracking a human in front},
  author={Jung, Eui-Jung and Yi, Byung-Ju and others},
  booktitle={2012 IEEE/RSJ International Conference on Intelligent Robots and Systems},
  pages={2411--2416},
  year={2012},
  organization={IEEE}
}

@inproceedings{nikdel2021lbgp,
  title={Lbgp: Learning based goal planning for autonomous following in front},
  author={Nikdel, Payam and Vaughan, Richard and Chen, Mo},
  booktitle={2021 IEEE International Conference on Robotics and Automation (ICRA)},
  pages={3140--3146},
  year={2021},
  organization={IEEE}
}

@inproceedings{nikdel2018hands,
  title={The hands-free push-cart: Autonomous following in front by predicting user trajectory around obstacles},
  author={Nikdel, Payam and Shrestha, Rakesh and Vaughan, Richard},
  booktitle={2018 IEEE International Conference on Robotics and Automation (ICRA)},
  pages={4548--4554},
  year={2018},
  organization={IEEE}
}

@article{liu2023close,
  title={Close-range human following control on a cane-type robot with multi-camera fusion},
  author={Liu, Haowen and Wu, Fengxian and Zhong, Bin and Zhao, Yijun and Zhang, Jiatong and Niu, Wenxin and Zhang, Mingming},
  journal={IEEE Robotics and Automation Letters},
  year={2023},
  publisher={IEEE}
}

@article{huzaefa2021force,
  title={Force distribution and estimation for cooperative transportation control on multiple unmanned ground vehicles},
  author={Huzaefa, Firhan and Liu, Yen-Chen},
  journal={IEEE transactions on cybernetics},
  volume={53},
  number={2},
  pages={1335--1347},
  year={2021},
  publisher={IEEE}
}

@inproceedings{ngo2022fault,
  title={Fault detection and isolation for four-wheel-driven omnidirectional automated guided vehicles with actuator faults},
  author={Ngo, Van-Tam and Tsai, Cheng-Tzung and Liu, Yen-Chen},
  booktitle={2022 IEEE/ASME International Conference on Advanced Intelligent Mechatronics (AIM)},
  pages={750--755},
  year={2022},
  organization={IEEE}
}

@article{williams2018information,
  title={Information-theoretic model predictive control: Theory and applications to autonomous driving},
  author={Williams, Grady and Drews, Paul and Goldfain, Brian and Rehg, James M and Theodorou, Evangelos A},
  journal={IEEE Transactions on Robotics},
  volume={34},
  number={6},
  pages={1603--1622},
  year={2018},
  publisher={IEEE}
}

@article{haramaki2020broadcast,
  title={A Broadcast Control System of Humanoid Robot by Wireless Marionette Style},
  author={Haramaki, Toshiyuki and Yatsuda, Akihito and Nishino, Hiroaki},
  journal={International Journal of Mechanical Engineering and Robotics Research},
  volume={9},
  number={2},
  pages={305--309},
  year={2020}
}

@article{goto2020method,
  title={A method for driving humanoid robot based on human gesture},
  author={Goto, Kenta and Nishino, Hiroaki and Yatsuda, Akihito and Tsutsumi, Hokuto and Haramaki, Toshiyuki},
  journal={International Journal of Mechanical Engineering and Robotics Research},
  volume={9},
  number={3},
  pages={447--452},
  year={2020}
}

\end{document}